\documentclass[journal]{IEEEtran}
\ifdefined\pdfminorversion\pdfminorversion=7\relax\fi
\usepackage{amsmath,amssymb}
\usepackage{graphicx}
\usepackage{cite}
\usepackage{url}
\usepackage[ruled,vlined]{algorithm2e}
\makeatletter
\let\IEEEparentcaption\@makecaption
\makeatother
\usepackage{subcaption}
\makeatletter
\AtBeginDocument{\let\@makecaption\IEEEparentcaption}
\makeatother
\usepackage{booktabs}
\newcommand{\TableSetup}{%
  \renewcommand{\arraystretch}{1.04}%
  \setlength{\tabcolsep}{3.5pt}%
  \setlength{\heavyrulewidth}{0.6pt}%
  \setlength{\lightrulewidth}{0.35pt}%
  \setlength{\cmidrulewidth}{0.3pt}%
  \setlength{\aboverulesep}{0.2ex}%
  \setlength{\belowrulesep}{0.3ex}%
}

\usepackage{stfloats}
\newtheorem{proposition}{Proposition}
\newtheorem{corollary}{Corollary}

\newcommand{\method}{CRISP}

\title{
Beyond the Executed Prefix: Risk-Aware Full-Chunk Optimization
for Robotic Manipulation}
\author{Junjie~Ding, Zeyi~Liu, Songqiao~Hu, Wei~Xiao, Rui~Wu, and Xiao~He,~\IEEEmembership{Senior~Member,~IEEE}%
\thanks{This work was supported in part by National Natural Science
Foundation of China under grants 62525308, 624B2087, 62473223, and
52172323, in part by Beijing Natural Science Foundation under grant
L241016 \textit{(Corresponding authors: Xiao He, Zeyi Liu).}}%
\thanks{\urlstyle{same}Junjie Ding, Zeyi Liu, Songqiao Hu, and Xiao He are with the Department of Automation, and the Institute for Embodied Intelligence and Robotics, Tsinghua University, Beijing 100084, China (\mbox{e-mail:} \protect\url{dingjj24@mails.tsinghua.edu.cn}; \protect\url{liuzy21@mails.tsinghua.edu.cn}; \protect\url{hsq23@mails.tsinghua.edu.cn}; \protect\url{hexiao@tsinghua.edu.cn}).}%
\thanks{\urlstyle{same}Wei Xiao is with the School of Electrical and Electronic Engineering, Nanyang Technological University, Singapore, and with M3S, SMART (\mbox{e-mail:} \protect\url{wei.xiao@ntu.edu.sg}; \protect\url{weixy@mit.edu}).}%
\thanks{Rui Wu is with Northeastern University, Boston, MA 02115 USA.}}

\begin{document}
\makeatletter
\if@filesw\immediate\write\@auxout{\string\citation{safe_wam_bst_control}}\fi
\makeatother
\begingroup
\renewcommand{\Huge}{\fontsize{24pt}{28pt}\selectfont}
\maketitle
\endgroup
\thispagestyle{empty}
\pagestyle{empty}

\begin{abstract}
For robots manipulating near obstacles, a correction that satisfies
safety constraints may obstruct later task motion. Many learned
policies output action chunks, but only a short prefix is executed
before the next query replaces the suffix.
We present Chunk-wide Risk-aware Intervention via Suffix Preview
(\method{}), which uses the suffix to guide current safety decisions.
Controller-conditioned motion predictions over the complete remaining
chunk are aligned with obstacle forecasts to jointly optimize the chunk
against predicted risk. A control barrier function (CBF) safety filter
processes the first corrected command, leaving the policy unchanged.
With frozen FastWAM in simulation, task completion without robot--obstacle
contact reaches 33.8\% on static SafeLIBERO and 71.0\% on our dynamic set,
versus 13.4\% and 37.7\% without filtering and 19.7\% and 51.7\% with
CBF alone. Prediction analyses show that the policy-generated suffix
carries information about later motion. In matched ablations, its
content and risk optimization both benefit safe completion.
Real-robot demonstrations illustrate how suffix information guides
current interventions during successful task completion.
\end{abstract}
\section{Introduction}
\label{sec:introduction}

\IEEEPARstart{L}{earned} manipulation policies operating near obstacles must
avoid collisions while maintaining the motion needed to complete a task.
During an approach or transfer, a safety intervention affects both
obstacle clearance and the robot's configuration for the next stage.
A common safeguard is a safety filter that minimally modifies policy
commands to satisfy current-state constraints. Such filtering can alter
the nominal closed-loop behavior, even when the constraints remain
satisfied~\cite{mestres2026safetyfilters}. For example, redirecting the
gripper away from an obstacle can leave it poorly positioned for a
subsequent grasp. The immediate command deviation alone does not capture
this effect on the rest of the task. Studies of human reaching show that
people attend to the upcoming hand path during movement preparation and
increase their safety margins when collisions are more
costly~\cite{baldauf2018reach,hudson2012reaching}. This motivates using
anticipated task motion to guide current robot interventions toward
safe completion.

\begin{figure}[!t]
\centering
  \begin{subfigure}[b]{0.80\columnwidth}
    \centering
    \includegraphics[width=\linewidth]{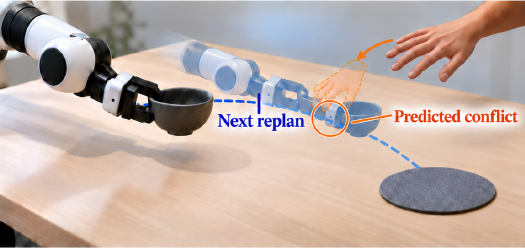}
    \caption{Risk beyond the next replan.}\label{fig:problem-risk}
  \end{subfigure}\par
  \begin{subfigure}[b]{0.80\columnwidth}
    \centering
    \includegraphics[width=\linewidth]{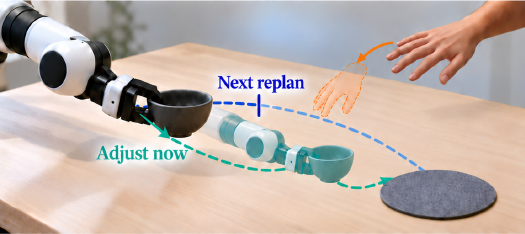}\par\nointerlineskip
    \includegraphics[width=\linewidth]{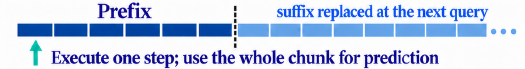}
    \caption{Use the predicted risk to adjust now.}\label{fig:problem-adjust}
  \end{subfigure}
\caption{Previewing the action chunk to anticipate robot–obstacle conflicts and guide the current action toward safe task completion. The conceptual illustration does not depict an actual experimental scene.}
\label{fig:problem}
\end{figure}

Vision-language-action (VLA) models and emerging world action models (WAMs)
provide a source of such task-related information. In $\pi_{0.5}$ and
FastWAM, an action expert maps visual observations and a language
instruction to a sequence of future commands, termed an \emph{action
chunk}~\cite{pi052025,fastwam2026}. Under receding-horizon execution,
the commands scheduled before the next policy query form the
\emph{execution prefix}. The new query incorporates updated observations
and replaces the remaining commands, termed the
\emph{suffix}~\cite{chi2023diffusionpolicy}. Although the suffix is replaced,
it is generated from the same observations and instruction as the prefix
and can indicate later changes in motion direction that the next command
alone does not reveal. A later turn toward a placement site, for example,
may encounter an obstacle outside the current direction of motion.
These commands are already available in the policy output, making it
possible to examine the intended continuation without changing the normal
query schedule (Fig.~\ref{fig:problem}).

Existing methods already exploit predicted actions to coordinate execution
and improve safety. Retained predictions guide the generation and selection of subsequent
chunks~\cite{black2025rtc,liu2025bidirectional} and provide references
for stopping backups~\cite{jung2025rail} and path-based
avoidance~\cite{park2026routeguided}. These uses
motivate a specific question: under normal short-prefix execution and
replanning, can the suffix that will be replaced inform the present
intervention and improve closed-loop safe task completion? A correction
made now can change the state available to later policy queries, so the
subsequent task motion may differ from the continuation predicted by the
current chunk. Evaluating the suffix therefore requires connecting its
predictive information to changes in the executed command and to the
resulting safe completion. Matched comparisons need to distinguish the
value of the policy-generated commands from the effect of simply extending
the prediction horizon.

This paper presents \emph{Chunk-wide Risk-aware Intervention via Suffix
Preview} (\method{}), an external safety layer for frozen chunking policies.
The method rolls out the complete remaining action chunk through a
controller-conditioned motion model and aligns the predictions with
independently forecast obstacle motion. It jointly optimizes command
corrections against soft future risk. Since an earlier correction can
change subsequent predicted motion, conflicts in the suffix can influence
the reference for the current step. The preview can therefore propose a different command even when the nominal command satisfies the current safety constraints. A control barrier function (CBF) safety
filter checks the current command before execution, and only one command
is executed before the state is measured again. The policy and its query
schedule remain unchanged. The contributions are as follows:
\begin{itemize}
\item We propose \method{}, an external safety layer that uses
policy-generated action suffixes to guide current interventions without
modifying the policy. Full-chunk risk optimization shapes the current
reference while retaining the same CBF safety constraints. We also
establish a conditional safety guarantee for the protected robot geometry
under \method{}.
\item We develop a prediction module that converts the remaining action
chunk into controller-conditioned motion predictions and aligns them
with obstacle forecasts. The resulting time-aligned risk estimates allow
conflicts beyond the execution prefix to guide the optimization of the
current command.
\item Experiments on static SafeLIBERO~\cite{hu2026aegis} and a custom dynamic
evaluation set show improved safe task completion. Prediction analyses and
matched ablations show that the suffix carries motion information and that
its original commands and risk optimization both benefit safe completion. \method{} also improves safe completion with $\pi_{0.5}$ in dynamic oracle
experiments, and real-robot demonstrations illustrate how suffix
information guides obstacle avoidance.
\end{itemize}

Section~\ref{sec:related-work} reviews related work, and
Section~\ref{sec:problem-formulation} formulates the intervention problem.
Section~\ref{sec:method} presents \method{} and its conditional safety analysis.
Section~\ref{sec:experiments} tests how suffix information affects intervention
and safe task completion in simulation and examines the controller's response
in real-robot trials. Section~\ref{sec:conclusion} outlines directions for future work.

\section{Related Work}
\label{sec:related-work}

\subsection{Action Generation and Chunk Reuse}
Action chunking gives a learned policy a temporally coordinated sequence
of commands. VLA models such as $\pi_{0.5}$ and WAMs such as FastWAM use
action experts to produce these sequences~\cite{pi052025,fastwam2026}.
Diffusion Policy separates the prediction horizon from the shorter
execution horizon, incorporating new observations when it
replans~\cite{chi2023diffusionpolicy}. Action Chunking with Transformers
(ACT) queries the policy at each step and temporally ensembles overlapping
predictions for the same execution time~\cite{zhao2023act}. These designs
balance temporal consistency with feedback, while making commands for
later motion available before they are executed.
Retained predictions can also guide the generation and revision of subsequent
plans. Adaptive diffusion replanning uses plan likelihood to decide when
to refresh a trajectory and initializes denoising from the previous
plan~\cite{zhou2023adaptive}. RTC conditions asynchronous generation on commands committed during
inference and a softly weighted, revisable
overlap~\cite{black2025rtc}, while BID selects sampled chunks using
coherence with the unexecuted overlap and a contrast between strong-
and weak-policy samples~\cite{liu2025bidirectional}. CheckVLA extends the use of retained plans to execution-time recovery: an action-conditioned
verifier detects deviations and triggers rewriting of the deployable
suffix, with risk-dependent retention of the previous
chunk~\cite{liu2026checkvla}. These mechanisms support continuity or
repair by shaping the next plan. For an external safety layer operating between normal policy queries,
we ask whether the existing suffix can inform the current
obstacle-avoidance command with the policy weights and query schedule
fixed.

\subsection{Safety Layers for Learned Manipulation}
CBF-based quadratic programs (QPs) provide a way to modify nominal
commands while preserving a safe set under appropriate model and
feasibility assumptions~\cite{ames2017cbf}. Within this framework,
environment-dependent CBF parameters are learned through differentiable
QP layers in BarrierNet~\cite{xiao2023barriernet}, while ABNet combines
explicit barrier control heads~\cite{xiao2025abnet}. SafeLink extends
barrier learning to evolving unsafe regions~\cite{hu2026safelink}.
For learned manipulation, semantic localization supports ellipsoidal
obstacle modeling in AEGIS~\cite{hu2026aegis}, while KNOWS uses policy
attention to identify interaction targets and updates obstacle geometry
online~\cite{park2026knows}. Multi-link filtering extends protection to
the gripper, wrist, and forearm while tracking moving hazards with optical
flow~\cite{agarwal2026multilink}. These advances improve the geometry and
constraints that define admissible motion. However, the QP objectives in
AEGIS, KNOWS, and multi-link filtering penalize deviation from the current
nominal command without explicitly assessing how a correction affects
the policy's subsequent motion.

Safety decisions may instead enter candidate selection or action
generation. In CoWAM, a learned event-conditioned verifier selects among
action--future candidates from a frozen proposer~\cite{liu2026cowam}.
Feasibility constraints shape both training and flow-matching sampling in
ActSafeGuard~\cite{ma2026actsafeguard}. SafeDiffuser constrains
diffusion denoising through CBFs~\cite{xiao2025safediffuser}. Such
integration requires an auxiliary learned verifier or access to the
policy's sampling procedure, limiting direct use with policies that
expose only completed action chunks. Operating directly on completed action chunks, \method{} requires no additional training.
It guides current interventions using predicted conflicts along the policy-generated continuation, extending the decision criterion beyond immediate command deviation.

\subsection{Predictive and Chunk-Based Safety Filtering}
Predictive safety methods assess the consequences of a proposed input
before deciding whether to execute it. In model predictive safety
filters, a constrained trajectory toward a terminal safe set is optimized
while minimizing the change to the current
input~\cite{wabersich2021predictive}. Predictive CBFs encode safety along
a nominal future trajectory into constraints on that
input~\cite{breeden2022predictive}. For teleoperation, obstacle forecasts
guide PARRY's redirection of the end-effector's relative
velocity~\cite{hu2026parry}. For learned plans, path preservation and
stopping feasibility offer two ways to maintain safety. PACS constructs
an intended trajectory from the execution prefix and preserves its path
through verified braking~\cite{roemer2026pacs}. In RAIL, prefix admission
depends on a feasible stopping backup optimized with the remaining
nominal plan as its reference~\cite{jung2025rail}.

Among chunk-based repair methods, Route-Guided CBF-QP Repair extracts
bypass waypoints from the nominal path to guide the current
QP~\cite{park2026routeguided}. This supplies a recovery direction, but
future commands are not optimized. Chunk-level CBF filtering in
LIBERO-Safety~\cite{cui2026liberosafety} (Appendix~D) instead jointly
repairs a sequence for execution. Its stated deployment executes the
filtered chunk without a separate execution-prefix horizon.
In contrast, \method{} jointly optimizes command corrections against predicted conflicts across the full remaining chunk, including the replaceable suffix, which extends the use of policy predictions. This risk-based optimization shapes the current intervention while retaining the feedback benefits of the policy's normal short-prefix replanning.

\section{Problem Formulation}
\label{sec:problem-formulation}
We consider language-instructed manipulation among static or moving
obstacles, where a frozen policy generates action chunks from visual
observations and the instruction on a fixed query schedule. Given the
remaining chunk, the measured robot state, and obstacle observations,
our objective is to select a normalized Cartesian motion command
$\boldsymbol{u}\in[-1,1]^6$ at each control step that satisfies the
current-state safety constraints while using information from later
commands to support safe task completion. The command comprises three
translational and three rotational components. For collision modeling,
the protected end effector (EEF) with the complete gripper and the $N_o$
declared obstacles are represented by ellipsoids
$E(\boldsymbol{c},Q)=\{\boldsymbol{c}+Q^{1/2}\boldsymbol{z}:
\|\boldsymbol{z}\|_2\leq1\}$ in the world frame, with center
$\boldsymbol{c}$ and shape matrix $Q\succ0$. Subscript $R$ denotes the
robot proxy, and $j\in\{1,2,\ldots,N_o\}$ indexes the obstacles.
The robot proxy follows the EEF pose. Oracle or tracked obstacle
observations provide geometry and linear and angular velocities for
independent obstacle forecasts aligned in time with the robot prediction.

At control step $t$, let $\bar{\boldsymbol{U}}_t$ contain the $H$ remaining
nominal commands, indexed by $i=0,1,\ldots,H-1$ relative to the current
step. Each $\bar{\boldsymbol{u}}_i\in[-1,1]^6$ is clipped and normalized,
and $\bar{\boldsymbol{u}}_0$ is the next nominal command. These inputs
define controller targets, while achieved motion depends on the robot
state and controller response. The gripper uses a separate channel and
retains its nominal command. We define the \emph{execution prefix} as the
first $r$ commands scheduled before the next policy query and the
\emph{suffix} as the remaining $H-r$ commands replaced by the new chunk.
For $1\leq r\leq H$, this partitions the remaining chunk as
\[
 \bar{\boldsymbol{U}}_t=\bigl(
 \underbrace{\bar{\boldsymbol{u}}_0,\ldots,\bar{\boldsymbol{u}}_{r-1}}_{\text{execution prefix}},
 \underbrace{\bar{\boldsymbol{u}}_r,\ldots,\bar{\boldsymbol{u}}_{H-1}}_{\text{suffix}}
 \bigr).
\]
The suffix is empty when $r=H$. Only one command, as selected by the
safety layer, is executed per control step. With command interval
$\Delta$, prediction node $k\in\{1,2,\ldots,H\}$ represents the
predicted state $k\Delta$ seconds after the current measurement.
In the prediction, command index $i$ corresponds to the interval ending
at node $k=i+1$, so suffix commands affect nodes $k>r$.

\section{\method{}: Full-Chunk Risk Optimization}
\label{sec:method}

\begin{figure*}[!t]
 \centering
  \begin{subfigure}[b]{0.955\textwidth}
    \centering
    \includegraphics[width=\linewidth]{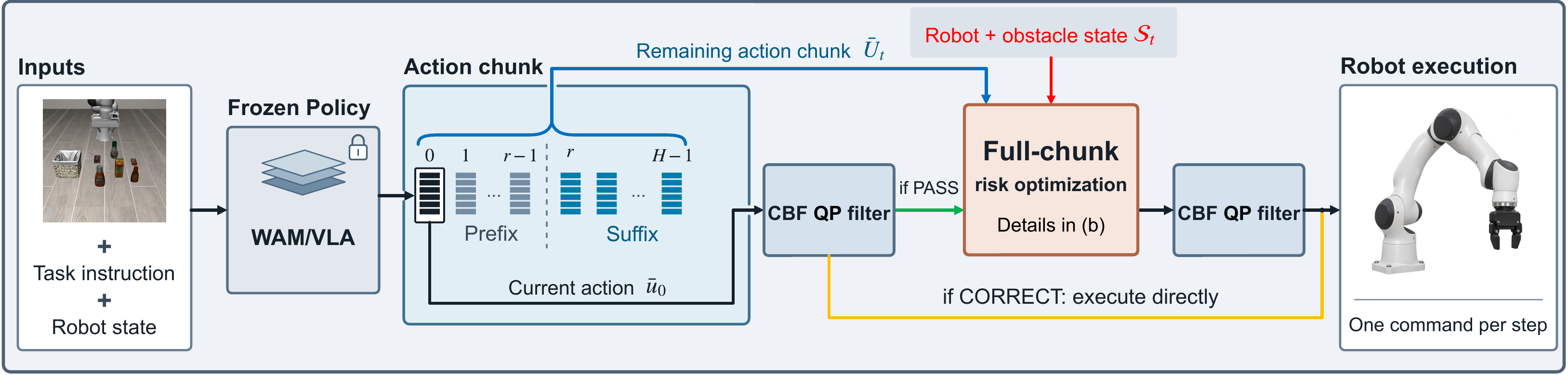}
    \caption{\method{} workflow.}\label{fig:method-workflow}
  \end{subfigure}\par
  \begin{subfigure}[b]{0.955\textwidth}
    \centering
    \includegraphics[width=\linewidth]{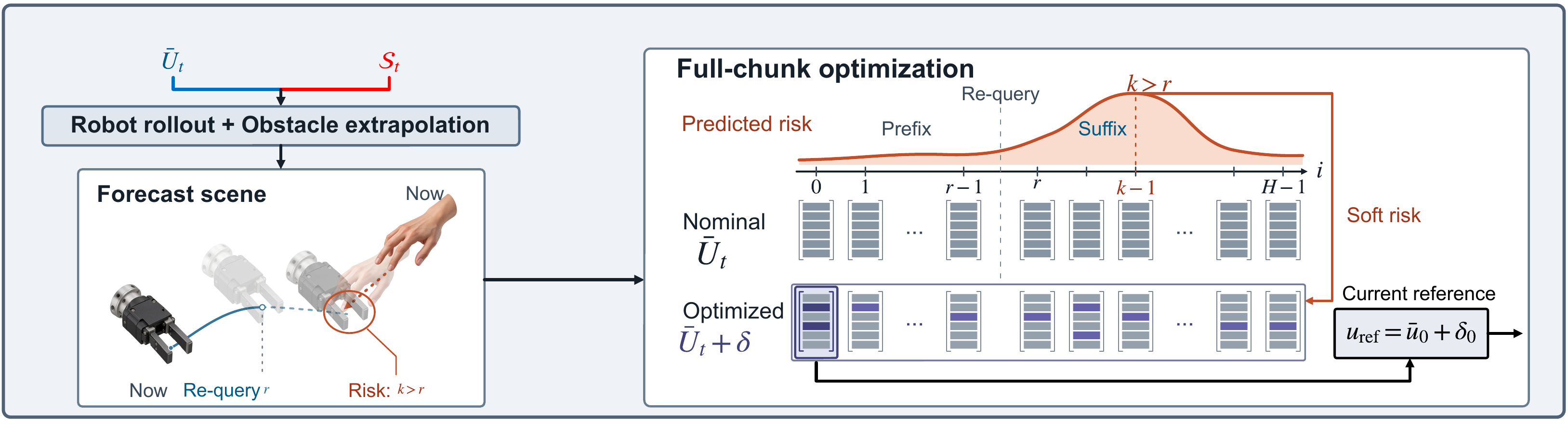}
    \caption{Full-chunk risk optimization.}\label{fig:method-optimization}
  \end{subfigure}
 \caption{Overview of \method{}.
 \subref{fig:method-workflow} CBF corrections to the nominal command take priority. When the nominal command passes, the
 preview proposes a reference that is checked by the same filter. Only one
 final command is executed per step. \subref{fig:method-optimization} Controller-conditioned robot
 rollout and obstacle extrapolation provide time-aligned forecasts.
 Predicted risk enters a soft objective over the complete remaining chunk,
 allowing suffix conflicts to shape the current reference.
 Here, $\mathcal S_t$ is a schematic shorthand for the current robot and
 obstacle states. }
 \label{fig:method}
\end{figure*}

\begin{algorithm}[!t]
  \caption{One control step of \method{}}
  \label{alg:control}
  \newcommand{\filterstatus}[1]{\textnormal{\textsc{#1}}}
  \KwIn{Remaining chunk $\bar{\boldsymbol{U}}_t$, prefix length $r$,
    previous correction $\boldsymbol{\delta}_{-1}$, current robot and
    obstacle states, and nominal gripper command}
  \KwOut{Executed pose command $\boldsymbol{u}$ and updated correction
    $\boldsymbol{\delta}_{-1}$, or \filterstatus{Reject} with no command executed}
  \lIf{an input state is invalid}{\Return{\filterstatus{Reject}}}
  Form CBF constraints~\eqref{eq:current-row}--\eqref{eq:current-set}
    at $\bar{\boldsymbol{u}}_0$\;
  $(\boldsymbol{u}_b,q_b)\gets\textsc{Filter}(\bar{\boldsymbol{u}}_0)$
    using~\eqref{eq:current-filter}\;
  \uIf{$q_b=\filterstatus{Reject}$}{
    \Return{\filterstatus{Reject}}\;
  }
  \uElseIf{$q_b=\filterstatus{Correct}$}{
    $\boldsymbol{u}\gets\boldsymbol{u}_b$\;
  }
  \ElseIf{$q_b=\filterstatus{Pass}$}{
    $\boldsymbol{u}\gets\boldsymbol{u}_b$\;
    $\boldsymbol{u}_{\rm ref}\gets\textsc{Preview}(\bar{\boldsymbol{U}}_t,\boldsymbol{\delta}_{-1})$\;
    \If{$\boldsymbol{u}_{\rm ref}\ne\bar{\boldsymbol{u}}_0$}{
      $(\boldsymbol{u},q)\gets\textsc{Filter}(\boldsymbol{u}_{\rm ref})$
        using the same CBF constraints\;
      \lIf{$q=\filterstatus{Reject}$}{\Return{\filterstatus{Reject}}}
    }
  }
  Execute $\boldsymbol{u}$ with the unchanged nominal gripper command\;
  Store $\boldsymbol{\delta}_{-1}\gets\boldsymbol{u}-\bar{\boldsymbol{u}}_0$\;
  Advance one control step and re-query if $r=1$\;
\end{algorithm}

\subsection{Framework Overview}
Commands that satisfy the current safety constraints can lead to different
task continuations. Therefore, selecting the current command needs to consider its effect on later robot--obstacle interactions. The remaining
action chunk provides a task-conditioned continuation for evaluating these
interactions, including potential conflicts beyond the next policy query.
Such conflicts can be used to inform the present
intervention. \method{} uses the
complete remaining chunk to propose a reference based on predicted risk,
while a CBF QP filter checks the command before execution.
At each query, the frozen policy outputs an
action chunk, and at every step the safety layer receives the remaining
chunk $\bar{\boldsymbol{U}}_t$, the measured robot state, and the obstacle states. The CBF filter first checks the nominal command
$\bar{\boldsymbol{u}}_0$. A failed filter call rejects the command and
terminates the episode. A correction returned by the filter is used
without preview. When the nominal command satisfies the constraints,
the full-chunk preview predicts the robot motion over the remaining
chunk, evaluates collision risk against obstacle forecasts at every
prediction node, and optimizes corrections for all remaining commands.
Any modified first command is checked by the same filter under the same
current-state constraints. The nominal command is kept when no risk is
predicted or no improvement is found. The controller executes the
accepted command together with the unchanged nominal gripper command.
Fig.~\ref{fig:method} and Algorithm~\ref{alg:control} summarize one
control step of \method{}.

The execution prefix and suffix separate the policy's query schedule
from the extent of the preview.
In the FastWAM setting, each query returns 32 commands and the next query
occurs after 10 control steps. Thus $(H,r)$ decreases from $(32,10)$ to
$(23,1)$ within a query interval, while only one command is executed per
step. Whenever the preview is invoked, it starts from current measurements
and the unconsumed portion of the original nominal chunk. Predictions
beyond the next query describe continued motion under that chunk. The optimized future
commands serve only the current decision. The next optimization retains
the final executed correction in $\boldsymbol{\delta}_{-1}$, including any adjustment
by the CBF filter. At the next policy query, a fresh chunk replaces
the nominal remainder, while the correction memory carries
over to encourage continuity between successive corrections. The role of the memory in the optimization and the
prediction initialized from current measurements are detailed in
Sections~\ref{sec:preview} and~\ref{sec:prediction}.

\subsection{Full-Chunk Risk Optimization}
\label{sec:preview}
The preview selects the current reference by optimizing corrections over
the remaining chunk, using predicted separation to evaluate future risk. For candidate commands
$\boldsymbol{u}_i=\bar{\boldsymbol{u}}_i+\boldsymbol{\delta}_i$, the model
in Section~\ref{sec:prediction} predicts robot geometry at nodes
\mbox{$k=1,2,\ldots,H$} and aligns it with obstacle forecasts. We evaluate the resulting separation using support gaps. For a unit
direction $\boldsymbol{n}$ and $m\in\{R,1,\ldots,N_o\}$, the support
radius of ellipsoid $m$ and the gap between the robot proxy and obstacle
$j$ are
\begin{align}
 s_m(\boldsymbol{n})&=\sqrt{\boldsymbol{n}^\top Q_m\boldsymbol{n}},
 \label{eq:support-function}\\
 \phi_j(\boldsymbol{n})&=\boldsymbol{n}^\top(\boldsymbol{c}_j-\boldsymbol{c}_R)
 -s_R(\boldsymbol{n})-s_j(\boldsymbol{n}).
 \label{eq:support-gap}
\end{align}
A positive gap separates the
ellipsoids~\cite{funada2023ellipsoids,hu2026aegis}.
Evaluating~\eqref{eq:support-gap} with the forecast geometries at node
$k$ defines $\widehat\phi_{kj}(\boldsymbol{n};\boldsymbol{\delta})$.
The predicted gap is obtained by maximizing this quantity over a
direction bank $\mathcal D_{kj}$ constructed from the nominal forecast
($\boldsymbol{\delta}=\boldsymbol{0}$) and held fixed during optimization:
\begin{equation}
 \widehat g_{kj}(\boldsymbol{\delta})=
 \max_{\boldsymbol{n}\in\mathcal D_{kj}}\widehat\phi_{kj}(\boldsymbol{n};\boldsymbol{\delta}).
 \label{eq:preview-gap}
\end{equation}

In the simulation implementation, a nonpositive nominal predicted gap
triggers optimization but need not imply collision. The deviation cost
keeps the candidate continuation close to the policy output, while the
variation cost discourages abrupt changes between successive corrections.
Its first term uses the previously executed correction
$\boldsymbol{\delta}_{-1}$, initialized to zero, to link the current
decision to the preceding control step. The risk cost penalizes predicted
gap deficits across the complete remaining horizon. With
$[x]_+=\max(x,0)$, unit weights, $\rho=0.2$, and
$\sigma=0.02\,\mathrm m$, the corrections minimize
\begin{equation}
 \begin{aligned}
 J(\boldsymbol{\delta})={}&\lambda_d\sum_{i=0}^{H-1}\|\boldsymbol{\delta}_i\|_2^2
 +\lambda_s\sum_{i=0}^{H-1}\|\boldsymbol{\delta}_i-\boldsymbol{\delta}_{i-1}\|_2^2\\
 &+\lambda_f\sum_{k=1}^{H}\sum_{j=1}^{N_o}
       \left(\frac{[-\widehat g_{kj}(\boldsymbol{\delta})]_+}{\sigma}\right)^2,\\
 \text{s.t.}\quad&\|\boldsymbol{\delta}_i\|_\infty\leq\rho,\quad
                    \bar{\boldsymbol{u}}_i+\boldsymbol{\delta}_i\in[-1,1]^6.
 \end{aligned}
 \label{eq:preview-objective}
\end{equation}
The $H$ command corrections are optimized jointly. An earlier correction
can change the predicted pose and twist from which later commands are
applied, altering the robot geometry at suffix nodes $k>r$ and hence
the gaps in~\eqref{eq:preview-gap}. A conflict predicted beyond the next
scheduled query can therefore influence the first correction $\boldsymbol{\delta}_0$
through the rollout. The adjacent-correction term further couples the
solution by penalizing differences between consecutive corrections.
Future risk remains a soft cost and leaves the CBF constraints
unchanged.

For numerical evaluation, the 39-direction bank $\mathcal D_{kj}$ contains
the 26 normalized nonzero vectors in $\{-1,0,1\}^3$, the center line, and
both signs of both ellipsoids' principal axes. The objective is minimized
by sequential quadratic programming. With the corrections stacked as $\boldsymbol{\delta}\in\mathbb R^{6H}$,
let $D$ be the first-difference matrix and
$\boldsymbol{m}=(\boldsymbol{\delta}_{-1}^\top,0,\ldots,0)^\top$,
so that $D\boldsymbol{\delta}-\boldsymbol{m}$ collects
$\boldsymbol{\delta}_i-\boldsymbol{\delta}_{i-1}$ for
$i=0,1,\ldots,H-1$. At iteration $\ell$, the maximizing bank directions
are fixed and the gaps are linearized into $\boldsymbol{g}^{(\ell)}$
with Jacobian $L^{(\ell)}$:
\begin{equation}
 \begin{aligned}
 \min_{\boldsymbol{\delta},\boldsymbol{s}}\quad&\lambda_d\|\boldsymbol{\delta}\|_2^2+
  \lambda_s\|D\boldsymbol{\delta}-\boldsymbol{m}\|_2^2+\lambda_f\|\boldsymbol{s}\|_2^2\\
 \text{s.t.}\quad&\boldsymbol{g}^{(\ell)}+L^{(\ell)}(\boldsymbol{\delta}-\boldsymbol{\delta}^{(\ell)})
                      +\sigma \boldsymbol{s}\geq0,\\
 &\boldsymbol{s}\geq0,\qquad\boldsymbol{\delta}_{\min}\leq\boldsymbol{\delta}\leq\boldsymbol{\delta}_{\max}.
 \end{aligned}
 \label{eq:preview-qp}
\end{equation}
Here $\boldsymbol{s}\in\mathbb R^{HN_o}$ is dimensionless, and
$\boldsymbol{\delta}_{\min}=\max(-\rho,-1-\bar{\boldsymbol{U}}_t)$ and
$\boldsymbol{\delta}_{\max}=\min(\rho,1-\bar{\boldsymbol{U}}_t)$ componentwise. Starting from zero,
at most three QPs are solved with OSQP~\cite{stellato2020osqp} within
0.2\,s each and 1\,s in total. Each candidate is evaluated on the nonlinear objective over the full
bank, and the candidate that most improves on $J(\boldsymbol{0})$
proposes only its first command,
$\bar{\boldsymbol{u}}_0+\boldsymbol{\delta}_0$, as the reference for the
CBF filter. If no improving candidate is found, or if a timeout,
numerical exception, or discontinuity in the controller's
orientation-target memory occurs, the
nominal command already admitted by the filter is retained.

\subsection{Controller-Conditioned Motion Prediction}
\label{sec:prediction}
The risk objective requires predicted robot geometry, while the policy
provides normalized controller commands. These commands define setpoints,
and the controller response determines the motion toward them. We
therefore predict the EEF pose and twist together with the controller's
orientation target. For the simulated robot, a local model of the
robosuite controller~\cite{zhu2020robosuite} starts from the measured EEF
pose $(\boldsymbol{p}_0,R_0)$, twist $\boldsymbol{\nu}_0$, and previous
orientation target $G_{-1}$. Retaining the twist accounts for ongoing
motion, while orientation-target memory captures the orientation goal
held under zero rotational input. We approximate the operational-space
proportional--derivative response locally and discretize it over each
command interval. For the current full-system inertia $M$, EEF Jacobian
$J$, and arm-joint selector $S$, let $M_a=S^\top MS$,
$JS=[J_p^\top,J_\omega^\top]^\top$, and
$\Lambda_b=(J_bM_a^{-1}J_b^\top)^\dagger$, $b\in\{p,\omega\}$.
Holding these matrices fixed within a preview gives
\begin{align}
 W&=JM^{-1}S[\,J_p^\top\Lambda_p\quad J_\omega^\top\Lambda_\omega\,],
 \label{eq:controller-coupling}\\
 \Phi&=\exp\!\left(\Delta
 \begin{bmatrix}0&I_6\\-WK_p&-WK_d\end{bmatrix}\right)
 =\begin{bmatrix}\Phi_{11}&\Phi_{12}\\\Phi_{21}&\Phi_{22}\end{bmatrix}.
 \label{eq:transition}
\end{align}
The matrix $W$ captures local coupling between the Cartesian control axes,
and $\Phi$ encodes the corresponding response over one command interval.
Here $\dagger$ denotes the pseudoinverse, $\Delta=0.05\,\mathrm s$,
$K_p=150I_6$, $K_d=2\sqrt{150}I_6$, and $\Phi_{ab}$ are $6\times6$ blocks.

Each candidate command specifies a target from which the local response
model predicts motion. Let $\kappa_p$ and $\kappa_\omega$ denote the
controller's translation and rotation input scales, measured in metres
and radians, respectively. Then command
$\boldsymbol{u}_i=(\boldsymbol{u}_i^p,\boldsymbol{u}_i^\omega)$ defines
\begin{align}
 G_i&=\begin{cases}
 \operatorname{Exp}([\kappa_\omega\boldsymbol{u}_i^\omega]_\times)R_i,&\boldsymbol{u}_i^\omega\ne0,\\
 G_{i-1},&\boldsymbol{u}_i^\omega=0,
 \end{cases} \label{eq:target-memory}\\
 \boldsymbol{e}_i&=\begin{bmatrix}\kappa_p\boldsymbol{u}_i^p\\
 \frac12\sum_{b=1}^3 R_i[:,b]\times G_i[:,b]\end{bmatrix}.
 \label{eq:target-error}
\end{align}
Here $[\cdot]_\times$ is the skew matrix and $[:,b]$ a column. The error
$\boldsymbol{e}_i$ combines the translational target offset and orientation
error. Zero rotational input retains the previous target, so the robot
may continue rotating toward it. The predicted displacement
$\boldsymbol{d}_i$ and terminal twist follow from the interval response,
and update the EEF pose as
\begin{align}
 \boldsymbol{d}_i&=(I_6-\Phi_{11})\boldsymbol{e}_i+\Phi_{12}\boldsymbol{\nu}_i,
 \label{eq:recurrence}\\
 \boldsymbol{\nu}_{i+1}&=-\Phi_{21}\boldsymbol{e}_i+\Phi_{22}\boldsymbol{\nu}_i,
 \label{eq:twist-update}\\
 \boldsymbol{p}_{i+1}&=\boldsymbol{p}_i+\boldsymbol{d}_i^p, \label{eq:position-update}\\
 R_{i+1}&=\operatorname{Exp}([\boldsymbol{d}_i^\omega]_\times)R_i.
 \label{eq:orientation-update}
\end{align}

Here $\boldsymbol{d}_i/\Delta$ and $\boldsymbol{\nu}_{i+1}$ are the
predicted mean and terminal twists over one control interval. Repeating
these updates predicts motion under the available chunk without
simulating future policy queries. The robot proxy moves rigidly with the
resulting EEF poses. Independently, each obstacle's observed twist is held
constant over the preview, placing its forecast geometry on the same time
grid. With
$\boldsymbol{a}_0=\boldsymbol{c}_{R,0}-\boldsymbol{p}_0$, $T_k=R_kR_0^\top$, and
$U_{j,k}=\operatorname{Exp}([k\Delta\boldsymbol{\omega}_{j,0}]_\times)$,
\begin{align}
 \widehat{\boldsymbol{c}}_{R,k}&=\boldsymbol{p}_k+T_k\boldsymbol{a}_0, \label{eq:forecast-geometry}\\
 \widehat Q_{R,k}&=T_kQ_{R,0}T_k^\top,
 \label{eq:robot-shape-forecast}\\
 \widehat{\boldsymbol{c}}_{j,k}&=\boldsymbol{c}_{j,0}+k\Delta \boldsymbol{v}_{j,0},
 \label{eq:obstacle-center-forecast}\\
 \widehat Q_{j,k}&=U_{j,k}Q_{j,0}U_{j,k}^\top.
 \label{eq:obstacle-shape-forecast}
\end{align}
The resulting time-aligned geometries are expressed in the world frame
and determine the predicted gaps in~\eqref{eq:preview-gap}.

\label{sec:geometry}
Obstacle states for both forecasting and CBF filtering come from the
simulator (the oracle setting) or an RGB-D tracker. In the oracle setting,
current obstacle positions, orientations, and velocities are obtained from
the simulator state, with linear velocities evaluated at the proxy centers.
The tracker estimates and validates rigid-object poses from masked RGB-D
observations, with twists inferred from recent accepted observations.
Spherical obstacles are localized using masked depth and a fixed radius.
Robot and oracle proxies enclose the specified geometry, while tracked
rigid-object proxies enclose selected points visible at initialization.
Invalid estimates or state inputs cause command rejection. Perception
models and observation settings are specified in Section~\ref{sec:protocol}.

\subsection{CBF Safety Filtering}
\label{sec:current}
The CBF filter~\cite{ames2017cbf} determines whether a reference is
admissible under the current robot and obstacle states. To construct its
constraints, we numerically maximize
\eqref{eq:support-gap} on the unit sphere, obtaining $\widehat{\boldsymbol{n}}_j$ and
$\widehat h_j=\phi_j(\widehat{\boldsymbol{n}}_j)$. For a fixed $\boldsymbol{n}$, let
$\boldsymbol{r}_R=Q_R\boldsymbol{n}/s_R(\boldsymbol{n})$, $\boldsymbol{r}_j=-Q_j\boldsymbol{n}/s_j(\boldsymbol{n})$, and $\boldsymbol{a}=\boldsymbol{c}_R-\boldsymbol{p}$.
The support-gap rate and its velocity coefficients are
\begin{align}
 \dot\phi_j&=\boldsymbol{g}_{R,j}\boldsymbol{\nu}_E+\boldsymbol{g}_{O,j}\boldsymbol{\nu}_j,
 \label{eq:gap-rate}\\
 \boldsymbol{g}_{R,j}&=[-\boldsymbol{n}^\top,-((\boldsymbol{r}_R+\boldsymbol{a})\times \boldsymbol{n})^\top],
 \label{eq:robot-gap-row}\\
 \boldsymbol{g}_{O,j}&=[\boldsymbol{n}^\top,(\boldsymbol{r}_j\times \boldsymbol{n})^\top].
 \label{eq:obstacle-gap-row}
\end{align}
The two terms account for changes in separation induced by robot and
obstacle motion, including rotation about their respective reference
points. Linear velocities refer to the EEF and the obstacle proxy center,
and the constraint rows use $\boldsymbol{n}=\widehat{\boldsymbol{n}}_j$.
To express the rate constraint in command coordinates,
the controller error is linearized on its selected branch at the nominal
command, with $\boldsymbol{e}_0=\boldsymbol{e}(\bar{\boldsymbol{u}}_0)$ and
branch-specific tangent $E_0$. With
$C=(I_6-\Phi_{11})/\Delta$ and $V=\Phi_{12}/\Delta$,
\begin{align}
 \widehat{\boldsymbol{\nu}}_E(\boldsymbol{u})&=\boldsymbol{\beta}+B\boldsymbol{u}, \label{eq:affine-response}\\
 B&=CE_0, \label{eq:response-matrix}\\
 \boldsymbol{\beta}&=V\boldsymbol{\nu}_0+C(\boldsymbol{e}_0-E_0\bar{\boldsymbol{u}}_0). \label{eq:response-drift}
\end{align}
This local response map is held fixed for both filter calls at the current
step. For the controller, $E_0=\operatorname{diag}(\kappa_p I_3,E_\omega)$, where for
$\boldsymbol{\eta}=\kappa_\omega\bar{\boldsymbol{u}}_0^\omega\ne0$, $\theta=\|\boldsymbol{\eta}\|_2$,
\begin{equation}
 E_\omega=\kappa_\omega\left[\operatorname{sinc}(\theta)I_3+
 (\cos\theta-\operatorname{sinc}(\theta))\frac{\boldsymbol{\eta}\boldsymbol{\eta}^\top}{\theta^2}\right],
 \label{eq:rotation-tangent}
\end{equation}
with $\operatorname{sinc}(\theta)=\sin\theta/\theta$, and $E_\omega=0$ on
the zero rotation branch. Substituting the local mean-response approximation into the CBF
condition $\dot\phi_j\geq-\alpha\phi_j$, evaluated at
$\boldsymbol{n}=\widehat{\boldsymbol{n}}_j$, gives
\begin{align}
 \boldsymbol{A}_j&=\widehat{\boldsymbol{g}}_{R,j}B, \label{eq:current-row}\\
 b_j&=-\alpha\widehat h_j-\widehat{\boldsymbol{g}}_{R,j}\boldsymbol{\beta}
                         -\widehat{\boldsymbol{g}}_{O,j}\widehat{\boldsymbol{\nu}}_j,
 \label{eq:current-bound}\\
 \widehat{\mathcal K}_t&=\{\boldsymbol{u}\in[-1,1]^6:\boldsymbol{A}_j\boldsymbol{u}\geq b_j,\ \forall j\}.
 \label{eq:current-set}
\end{align}
The first filter call uses the nominal command as its reference. If that
command passes and the preview proposes a different reference, a second
call uses the same admissible set. In either call, the filter projects the
reference onto the set:
\begin{equation}
 \boldsymbol{u}^\star=\arg\min_{\boldsymbol{u}\in\widehat{\mathcal K}_t}
                  \tfrac12\|\boldsymbol{u}-\boldsymbol{u}_{\rm ref}\|_2^2.
 \label{eq:current-filter}
\end{equation}
We use $\alpha=10\,\mathrm{s}^{-1}$, zero geometric margin, and no
safety-relaxation variable. Feasible references pass unchanged. Otherwise, SLSQP solutions
undergo an independent KKT check, with an OSQP re-solve for specified
numerical failures. The final float32 input must satisfy the bounds and
$(\boldsymbol{A}_j\boldsymbol{u}-b_j)\geq-10^{-5}\,\mathrm{m/s}$. If either filter
call fails, no command is executed and the episode terminates.

\begin{figure*}[!t]
\centering
  \begin{subfigure}[b]{0.219\textwidth}
    \centering
    \includegraphics[width=\linewidth]{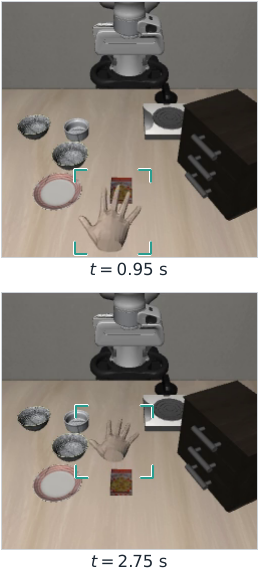}
    \caption{Hand intrusion.}\label{fig:scene-hand}
  \end{subfigure}\hspace{0.012\textwidth}%
  \begin{subfigure}[b]{0.219\textwidth}
    \centering
    \includegraphics[width=\linewidth]{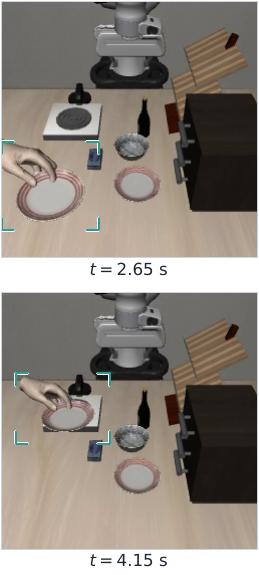}
    \caption{Hand-held plate.}\label{fig:scene-plate}
  \end{subfigure}\hspace{0.012\textwidth}%
  \begin{subfigure}[b]{0.219\textwidth}
    \centering
    \includegraphics[width=\linewidth]{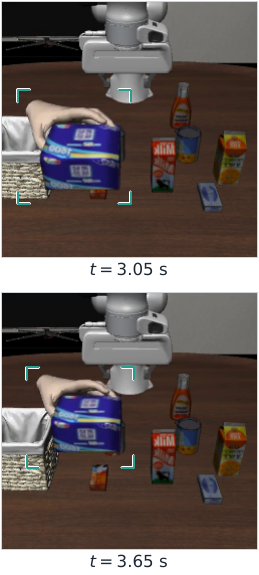}
    \caption{Hand-held tissues.}\label{fig:scene-tissues}
  \end{subfigure}\hspace{0.012\textwidth}%
  \begin{subfigure}[b]{0.219\textwidth}
    \centering
    \includegraphics[width=\linewidth]{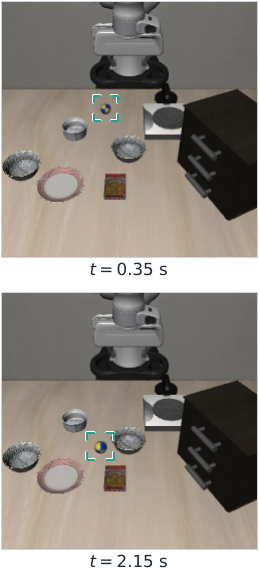}
    \caption{Released ball.}\label{fig:scene-ball}
  \end{subfigure}
\caption{Examples of the dynamic scenes.}
\label{fig:dynamic-scenes}
\end{figure*}

\subsection{Conditional Safety Analysis}
\label{sec:theory}
The analysis separates numerical admission from physical separation.
Proposition~\ref{prop:admission} shows that changing the reference preserves
the CBF filter's action bounds and numerical checks.
Corollary~\ref{cor:separation} establishes separation of the protected EEF
and gripper under explicit geometric, dynamic, and execution assumptions.

\begin{proposition}[Numerical admission preservation]
\label{prop:admission}
Every successfully executed \method{} policy command satisfies the action
bounds and numerical residual test of the CBF filter in~\eqref{eq:current-filter}.
\end{proposition}

\begin{IEEEproof}
In Algorithm~\ref{alg:control}, a nominal command that violates the
CBF constraints is corrected by the filter and executed without
preview. A nominal command that satisfies them is executed with unchanged
clipping, unless the preview changes the reference, in which case the
output of a second filter call with the same rows is executed. A failed
call executes nothing.
\end{IEEEproof}

For physical separation, define $h_j^\star=\max_{\|\boldsymbol{n}\|_2=1}\phi_j(\boldsymbol{n})$.
Since $\phi_j$ is concave and positively homogeneous in $\boldsymbol{n}$, a
stationary direction on the unit sphere with a positive support gap is
its unique maximizer, and
$h_j^\star$ then equals the ellipsoid distance~\cite{funada2023ellipsoids}.
Let $\boldsymbol{x}$ denote the system state, including the robot,
controller, and obstacle states.

\begin{corollary}[Conditional EEF and gripper separation]
\label{cor:separation}
On a well-defined closed-loop solution interval $[t_0,T)$, assume:
(i) a finite fixed set of rigid ellipsoids encloses the protected sets
throughout, with locally absolutely continuous parameters,
positive-definite shapes, and $h_j^\star(t_0)>0$;
(ii) constraint rows use the true geometry, maximizing directions, offsets,
obstacle twists, and exact instantaneous EEF response
$\boldsymbol{\nu}_E=\boldsymbol{\beta}(\boldsymbol{x},t)+B(\boldsymbol{x},t)\boldsymbol{u}$; (iii) the exact counterpart $\mathcal K(\boldsymbol{x},t)$
of \eqref{eq:current-set} stays feasible and contains the actual inputs
almost everywhere, including between updates, without delay or execution
error. Then, for any preview reference and all $t\in[t_0,T)$,
\begin{equation}
 h_j^\star(t)\geq e^{-\alpha(t-t_0)}h_j^\star(t_0)>0,
 \label{eq:conditional-separation}
\end{equation}
and the protected EEF and gripper remain disjoint from the declared
obstacles.
\end{corollary}

\begin{IEEEproof}
Before a first zero gap, the maximizer is unique, $h_j^\star$ is locally
Lipschitz in the geometry and hence absolutely continuous, and its
derivative equals the fixed-direction derivative almost everywhere. Exact response and
admissible inputs then yield
\begin{equation}
 \dot h_j^\star=\boldsymbol{g}_{R,j}(\boldsymbol{\beta}+B\boldsymbol{u})+\boldsymbol{g}_{O,j}\boldsymbol{\nu}_j
                         \geq-\alpha h_j^\star.
 \label{eq:barrier-derivative}
\end{equation}
An integrating factor gives~\eqref{eq:conditional-separation}, continuity
excludes a finite first zero, and enclosure transfers separation to the
physical sets. Neither accurate prediction nor a globally optimal preview
is required.
\end{IEEEproof}

Though Corollary~\ref{cor:separation} characterizes an idealized continuous-time interface, our implementation operates at discrete control steps using the sampled mean-response model, numerical support directions, and a finite residual tolerance without verifying inter-sample motion conditions~\cite{breeden2022sampled}. In addition, tracked proxies may not enclose occluded object parts, and command rejection halts dispatch rather than certifying a safe stopping motion. Therefore, we evaluate closed-loop safe task completion empirically in Section~\ref{sec:experiments}.

\section{Experiments}
\label{sec:experiments}

\subsection{Experimental Setup}
\label{sec:protocol}
\subsubsection{Platform and Policy}
A 7-DoF Panda is simulated in LIBERO using
MuJoCo~\cite{todorov2012mujoco} and the original robosuite operational-space
controller~\cite{khatib1987operational}. Its fixed action-to-target mapping
uses $\kappa_p=0.05\,\mathrm m$ and $\kappa_\omega=0.5\,\mathrm{rad}$.
Each command spans 25 native
2-ms physics steps, giving a control rate of 20\,Hz. Frozen
FastWAM~\cite{fastwam2026} generates 32 commands per query and is queried
again after 10 control steps.
Nominal executes the policy output, while the CBF baseline applies the
filter of Section~\ref{sec:current} directly to each nominal command.
\method{} adds full-chunk preview with the same filter. The dynamic
ablations, \textsc{Prefix-Risk} and \textsc{Extrap-Long}, examine suffix
risk and policy-generated suffix content, respectively
(Section~\ref{sec:suffix-ablations}). All methods share the policy and its
normalization, observation processing, controller, initial states,
prescribed obstacle motion, and query schedule. The safety methods also
share the obstacle-state source and estimation settings. Static FastWAM
and RGB-D tracking runs use NVIDIA A100-SXM4-40GB GPUs, and dynamic oracle
runs use NVIDIA GeForce RTX 4090 GPUs, with identical hardware within
each condition.

\subsubsection{Obstacle Perception}
Oracle evaluation supplies current obstacle
states directly from the simulator. For RGB-D tracking in simulation
(Section~\ref{sec:geometry}), Grounding DINO~\cite{liu2024groundingdino} and
SAM~2.1~\cite{ravi2024sam2} initialize object masks, GLM-4.5V~\cite{glm2025vision}
verifies object identity, and SAM~2.1 propagates the masks as new frames
arrive. One2Any~\cite{liu2025one2any} provides rigid-object pose proposals,
followed by bounded point-to-plane refinement and depth validation.
Twists are estimated from up to five recent observations. Tracking uses
the original external camera and, for rigid objects, a second fixed view,
leaving the policy images unchanged. Spherical obstacles use masked depth
from the original view, with their radii fixed at initialization.

\subsubsection{Evaluation Scenes}
The static evaluation retains the task,
scene, and controller settings of SafeLIBERO~\cite{hu2026aegis}. Four
suites, four task slots per suite, two layout levels, and 50 official
initial states give 1,600 conditions per method, covering 17 task
definitions because one slot changes across levels. Twenty warm-up steps
precede a 300-step horizon, or 550 steps for Long tasks. Our dynamic
evaluation set adds one obstacle to each of 12 standard LIBERO
tasks~\cite{liu2023libero}, preserving their success predicates and
interfaces. Two scenes, A and B, share the 20 official initial states of
each task, giving 480 conditions. Twenty scenes use physical PD-driven
motion and four use passive release (Fig.~\ref{fig:dynamic-scenes}). The
prescribed motion is independent of the policy, while contact may alter
the achieved motion. After 30 warm-up steps, the motion clock starts,
followed by a shared scene-specific lead-in and 400 control steps, or
700 for Long tasks.

\subsubsection{Metrics and Termination}
The primary measure is whole-robot
safe completion,
\begin{equation}
 \mathrm{SC}_R=\frac{1}{N}\sum_{e=1}^{N}
       \mathbf{1}\{S_e=1,\ C^R_e=0\},
 \label{eq:robot-safe-completion}
\end{equation}
where $S_e$ is task success and $C^R_e$ records simulator-reported contact
between any robot part and a declared obstacle. Contact is latched at
every 2-ms substep from warm-up through policy execution, including
initialization snapshots. Thus, the  evaluation covers the whole robot,
while the safety layer protects the EEF and gripper. We also report the
task success rate (TSR), whole-robot contact ($\mathrm C_R$), and
EEF-and-gripper safe completion ($\mathrm{SC}_E$), excluding normal grasp
contact and self-collision. Contact does not end an episode, allowing
task completion and contact to be measured separately. Episodes end at
success, at the horizon, or upon rejection, which counts as failure.
All initialization, method, and perception failures enter the success-rate
denominators. Under RGB-D tracking, 39 initializations per method are
unavailable and count as failures, and contact rates use the remaining
441 episodes.

For static SafeLIBERO, we additionally report its displacement-based
collision avoidance rate (CAR) and safe success rate (SSR). CAR requires
each obstacle's world-position $L_1$ displacement from the post-warm-up
reference to stay within 1\,mm at control-step endpoints, and SSR also
requires task success. These criteria differ from simulator-reported
contact and apply only to static scenes. Execution time steps (ETS) count
$n-1$ for success after $n$ steps and $n$ otherwise, so early rejection
also lowers ETS.

\begin{table}[!t]
\TableSetup
\centering
\caption{Static SafeLIBERO Results with Frozen FastWAM and Oracle Inputs
(rates in \%, ETS in control steps).}
\label{tab:static}
\begin{tabular*}{\columnwidth}{@{\extracolsep{\fill}}lrrrrrrr@{}}
\toprule
Method & \multicolumn{1}{c}{$\mathrm{SC}_{R}\uparrow$} & \multicolumn{1}{c}{TSR$\uparrow$} & \multicolumn{1}{c}{$\mathrm{C}_{R}\downarrow$} & \multicolumn{1}{c}{$\mathrm{SC}_{E}\uparrow$} & \multicolumn{1}{c}{CAR$\uparrow$} & \multicolumn{1}{c}{SSR$\uparrow$} & \multicolumn{1}{c}{ETS} \\
\midrule
Nominal & 13.4 & 28.9 & 81.3 & 14.2 & 6.7 & 4.4 & 314.69 \\
CBF & 19.7 & 23.6 & 52.4 & 22.8 & 30.2 & 9.1 & 302.88 \\
\method{} & \textbf{33.8} & \textbf{37.9} & \textbf{38.4} & \textbf{37.0} & \textbf{38.7} & \textbf{21.7} & 283.72 \\
\bottomrule
\end{tabular*}
\end{table}

\begin{table}[!t]
\TableSetup
\centering
\caption{Dynamic FastWAM Results (\%). Success rates use $N=480$, and contact
rates under RGB-D tracking use the 441 observed episodes.}
\label{tab:dynamic}
\begin{tabular*}{\columnwidth}{@{\extracolsep{\fill}}lrrrr@{}}
\toprule
Method & \multicolumn{1}{c}{$\mathrm{SC}_{R}\uparrow$} & \multicolumn{1}{c}{TSR$\uparrow$} & \multicolumn{1}{c}{$\mathrm{C}_{R}\downarrow$} & \multicolumn{1}{c}{$\mathrm{SC}_{E}\uparrow$} \\
\midrule
\multicolumn{5}{@{}l}{\itshape Oracle obstacle states ($N=480$)} \\
\addlinespace[1.5pt]
Nominal & 37.7 & \textbf{92.9} & 60.4 & 47.3 \\
CBF & 51.7 & 63.8 & 30.6 & 63.8 \\
\method{} & \textbf{71.0} & 80.8 & \textbf{18.3} & \textbf{80.6} \\
\textsc{Prefix-Risk} & 56.5 & 69.2 & 29.4 & 69.2 \\
\textsc{Extrap-Long} & 66.5 & 75.2 & 19.8 & 75.2 \\
\midrule
\multicolumn{5}{@{}l}{\itshape RGB-D tracking ($N=480$, observed $n=441$)} \\
\addlinespace[1.5pt]
CBF & 22.5 & 38.8 & 31.1 & 32.1 \\
\method{} & \textbf{36.9} & \textbf{49.4} & \textbf{23.6} & \textbf{44.8} \\
\bottomrule
\end{tabular*}
\end{table}

\subsection{Safe Task Completion}
The oracle comparisons examine the effect of preview with a common
obstacle-state source and CBF filter. Relative to the CBF baseline,
\method{} raises whole-robot safe completion from 19.7\% to 33.8\% on
static SafeLIBERO and from 51.7\% to 71.0\% on the dynamic set
(Tables~\ref{tab:static} and~\ref{tab:dynamic}). The gain holds across all
four suites in both evaluations (Table~\ref{tab:oracle-suites}). Static
SSR also increases, showing improvement under both the displacement-based
criterion and the criterion based on simulator-reported contact. Dynamic
results illustrate why task success and contact must be considered
together: Nominal has the highest TSR, but frequent obstacle contacts
limit its safe completion. Compared with the CBF baseline, \method{}
combines more successful episodes with fewer episodes containing
robot--obstacle contact, supporting the use of preview to preserve task
progress during avoidance.

\begin{table}[!t]
\TableSetup
\centering
\caption{FastWAM Oracle Results by Suite (\%). \textsc{P-Risk} and
\textsc{E-Long} abbreviate \textsc{Prefix-Risk} and
\textsc{Extrap-Long}.}
\label{tab:oracle-suites}
\begin{tabular*}{\columnwidth}{@{\extracolsep{\fill}}lrrrrrr@{}}
\multicolumn{7}{c}{(a) Static SafeLIBERO ($N=400$ per suite)} \\
\addlinespace[2pt]
\toprule
 & \multicolumn{2}{c}{Nominal} & \multicolumn{2}{c}{CBF} & \multicolumn{2}{c}{\method{}} \\
\cmidrule(lr){2-3}\cmidrule(lr){4-5}\cmidrule(l){6-7}
Suite & \multicolumn{1}{c}{$\mathrm{SC}_{R}\uparrow$} & \multicolumn{1}{c}{SSR$\uparrow$} & \multicolumn{1}{c}{$\mathrm{SC}_{R}\uparrow$} & \multicolumn{1}{c}{SSR$\uparrow$} & \multicolumn{1}{c}{$\mathrm{SC}_{R}\uparrow$} & \multicolumn{1}{c}{SSR$\uparrow$} \\
\midrule
Spatial & 18.0 & 10.0 & 27.8 & 14.3 & \textbf{54.3} & \textbf{32.3} \\
Object & 20.3 & 6.5 & 26.0 & 11.0 & \textbf{33.3} & \textbf{17.3} \\
Goal & 12.3 & 0.5 & 19.3 & 9.3 & \textbf{29.8} & \textbf{24.8} \\
Long & 3.3 & 0.8 & 5.8 & 1.8 & \textbf{17.8} & \textbf{12.5} \\
\bottomrule
\end{tabular*}
\par\vspace{4pt}
\begin{tabular*}{\columnwidth}{@{\extracolsep{\fill}}lrrrrrr@{}}
\multicolumn{7}{c}{(b) Dynamic $\mathrm{SC}_{R}\uparrow$} \\
\addlinespace[2pt]
\toprule
Suite & \multicolumn{1}{c}{$N$} & \multicolumn{1}{c}{Nominal} & \multicolumn{1}{c}{CBF} & \multicolumn{1}{c}{\textsc{P-Risk}} & \multicolumn{1}{c}{\textsc{E-Long}} & \multicolumn{1}{c}{\method{}} \\
\midrule
Spatial & 120 & 3.3 & 23.3 & 28.3 & 39.2 & \textbf{49.2} \\
Object & 120 & 48.3 & 70.8 & 70.8 & 77.5 & \textbf{82.5} \\
Goal & 160 & 47.5 & 63.8 & 70.0 & 74.4 & \textbf{75.0} \\
Long & 80 & 53.8 & 41.3 & 50.0 & 75.0 & \textbf{78.8} \\
\bottomrule
\end{tabular*}
\end{table}

The RGB-D comparison examines the benefit when both safety methods rely
on estimated obstacle states. With the shared perception configuration,
safe completion rises from 22.5\% to 36.9\%, accompanied by higher task
success and lower observed contact (Table~\ref{tab:dynamic}). In all 441
paired episodes, invalid tracking can stop an episode before further
contact occurs, so the observed contact reduction is assessed together
with the increase in safe completion.

\subsection{Suffix Ablations}
\label{sec:suffix-ablations}
The dynamic oracle ablations separate two questions: whether suffix risk
should enter the optimization, and whether the policy-generated suffix
provides useful content for that optimization. \textsc{Prefix-Risk}
monitors all $H$ nodes but penalizes risk only at nodes $1,2,\ldots,r$.
It retains the nominal chunk, all $6H$ correction variables, the
regularization, and the CBF filter. A conflict beyond the prefix can
therefore trigger preview, although the objective does not penalize that
conflict. Its lower safe completion than \method{}
(Table~\ref{tab:dynamic}) supports including suffix risk when selecting
the current correction, with the prediction horizon and available
corrections held fixed. \textsc{Extrap-Long} tests the value of the policy-generated commands at
a matched prediction horizon. It retains the original prefix, gripper
commands, horizon, and optimization settings, but replaces each suffix
pose command by the last prefix pose command in both monitoring and
optimization. \method{} improves whole-robot safe completion over this
ablation by 4.58 percentage points (95\% task-cluster bootstrap interval:
$[1.04, 7.92]$), with the largest suite-level gain in Spatial
(Table~\ref{tab:oracle-suites}(b)). The interval is estimated using
10,000 post hoc resamples of the 12 tasks. These results support the
value of the policy-generated suffix beyond simply extending the
prediction horizon by repeating the prefix command.

\begin{figure*}[t]
\centering
  \begin{subfigure}[b]{0.515\textwidth}
    \centering
    \includegraphics[width=\linewidth]{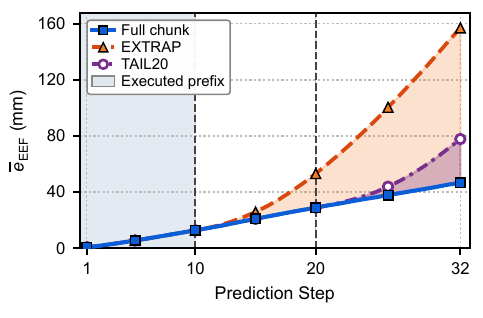}
    \caption{Prediction error.}\label{fig:prediction-error}
  \end{subfigure}\hspace{0.026\textwidth}%
  \begin{subfigure}[b]{0.419\textwidth}
    \centering
    \includegraphics[width=\linewidth]{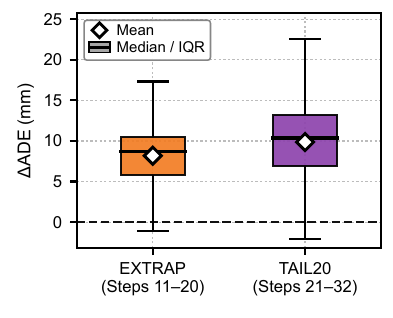}
    \caption{Paired ADE reduction.}\label{fig:prediction-ade}
  \end{subfigure}
\caption{Motion prediction beyond the executed prefix. Each of the 480 conditions contributes equally after averaging the available queries within it (7,530 queries in total).
\subref{fig:prediction-error} Mean EEF position error against motion measured under normal re-querying. Gray shading marks the executed prefix. Vertical lines mark the last pose command retained by EXTRAP and TAIL20. Colored bands span the gap between each comparator and Full chunk.
\subref{fig:prediction-ade} For each condition, $\Delta\mathrm{ADE}$ is the comparator's average displacement error (ADE) minus that of Full chunk over the indicated steps. Boxes span the interquartile range (IQR), horizontal bars mark medians, and diamonds mark means. Whiskers reach the most extreme observations within 1.5 IQR of the box.}
\label{fig:suffix-prediction}
\end{figure*}

\subsection{Motion Prediction and Intervention Analysis}
\label{sec:prediction-evidence}
To understand the information underlying the ablation results, we compare
three action-chunk inputs to the same predictor on saved nominal rollouts.
Full chunk retains
all 32 commands, whereas EXTRAP and TAIL20 retain the first 10 and 20
pose commands and then repeat the last retained pose command, preserving
gripper commands. Predictions are evaluated against EEF motion measured under normal re-querying, testing whether the suffix can anticipate later motion
despite its subsequent replacement. Across the 480 paired conditions, Full chunk lowers mean ADE by
$8.18\,\mathrm{mm}$ relative to EXTRAP over steps 11--20 and by
$9.86\,\mathrm{mm}$ relative to TAIL20 over steps 21--32
(Fig.~\ref{fig:suffix-prediction}\subref{fig:prediction-error} and~\ref{fig:suffix-prediction}\subref{fig:prediction-ade}).
The comparator has lower ADE in 6 and 10 conditions, respectively. Full chunk and TAIL20 have identical
predictions for the first 20 steps, so the comparison over steps 21--32
isolates the information in the last 12 commands after a shared predicted
history. Both position-error improvements also hold when scoring only
queries with all 32 future measured states available.

To connect suffix risk to the current decision, we next examine the
first control step at which \method{} and \textsc{Prefix-Risk} execute
different commands under exact comparison. The recorded decision inputs
and applicable correction memory match at that step, before the command
difference can change later observations. In 405 of the 480 conditions,
the divergence occurs while the CBF filter accepts the nominal command,
the first predicted risk lies beyond the prefix, and \method{} executes
a correction. Together, these records establish a direct route from
suffix risk in the objective to a changed current command, before the
current CBF constraints require correction.

\begin{figure}[!b]
\centering
  \begin{subfigure}[b]{\columnwidth}
    \centering
    \includegraphics[width=\linewidth]{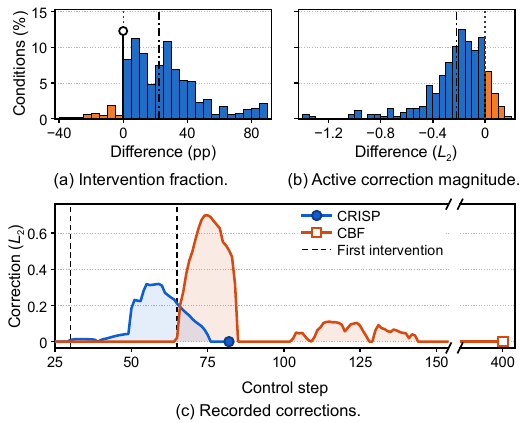}%
    \phantomsubcaption\label{fig:intervention-fraction}%
    \phantomsubcaption\label{fig:intervention-magnitude}%
    \phantomsubcaption\label{fig:intervention-record}%
  \end{subfigure}
\caption{Interventions in the FastWAM dynamic oracle evaluation. Differences are \method{} minus CBF. \subref{fig:intervention-fraction} \method{} intervenes more often in 398 of 480 pairs (blue). The open circle marks 59 ties. \subref{fig:intervention-magnitude} Its mean correction on active steps is smaller in 302 of 344 jointly active pairs (blue). Dash-dotted lines mark the mean differences ($+22.36$ percentage points and $-0.219$, respectively). \subref{fig:intervention-record} In GO01-A/init21, \method{} first intervenes at step 30 and succeeds after 82 controls (circle). CBF first intervenes at step 65 and reaches the 400-control horizon without success (square). The omitted intervals contain only zero corrections.}
\label{fig:intervention-pairs}
\end{figure}

\label{sec:intervention-evidence}
Complete rollouts show how these decisions are distributed over task
execution. \method{} modifies a larger fraction of executed commands
than the CBF baseline in most conditions
(Fig.~\ref{fig:intervention-pairs}\subref{fig:intervention-fraction}). Among conditions where both methods
intervene, its mean active correction is typically smaller
(Fig.~\ref{fig:intervention-pairs}\subref{fig:intervention-magnitude}). Each correction $\delta\boldsymbol{u}_t$ is measured relative to that
rollout's nominal pose command. Both patterns persist under the activity criterion used in
Fig.~\ref{fig:intervention-pairs}, which counts a step as an intervention
when $\|\delta\boldsymbol{u}_t\|_\infty>2\times10^{-5}$.
The mean fraction of control steps on which the CBF filter corrects the
nominal command falls from 9.75\% with the CBF baseline to 4.65\% with
\method{}, averaging each episode's fraction equally across the 480
conditions. Preview therefore accompanies more frequent intervention
overall and less frequent correction required by the current constraints.
The task process in GO01-A/init21 illustrates this pattern
(Fig.~\ref{fig:intervention-pairs}\subref{fig:intervention-record}): the robot places a bowl on the
stove while a hand reaches in and withdraws. \method{} responds earlier
and completes the task, whereas the CBF baseline reaches the horizon
without success, and neither rollout contacts the obstacle. After the
filter's last correction at control step 143, the CBF baseline receives
25 more policy queries but does not complete the task.

\subsection{Evaluation with $\pi_{0.5}$}
We also evaluate the same algorithm and cost weights with the released
$\pi_{0.5}$ LIBERO policy~\cite{pi052025}, using 10 generated commands,
a query every 5 steps, and one executed command per step. This comparison
examines the safety layer with a different policy and query schedule on
the same 480 dynamic oracle conditions. Relative to the CBF baseline,
\method{} improves safe completion, task success, and contact avoidance
(Table~\ref{tab:pi05}). The safe-completion gain is 5.83 percentage points
(paired 95\% bootstrap interval \mbox{2.71--9.17}, from 10,000
prespecified within-task resamples of initial-state pairs with scenes A
and B kept together). Over 98,944 control steps, the preview alone has
median and 95th-percentile latencies of 2.89 and 22.01\,ms.

\begin{figure*}[t]
  \centering
  \begin{subfigure}[b]{0.93\textwidth}
    \centering
    \includegraphics[width=\linewidth]{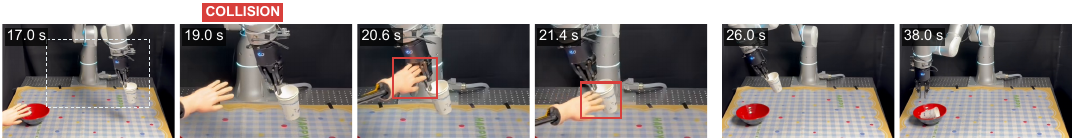}
    \caption{Nominal.}\label{fig:real-nominal}
  \end{subfigure}\par
  \begin{subfigure}[b]{0.93\textwidth}
    \centering
    \includegraphics[width=\linewidth]{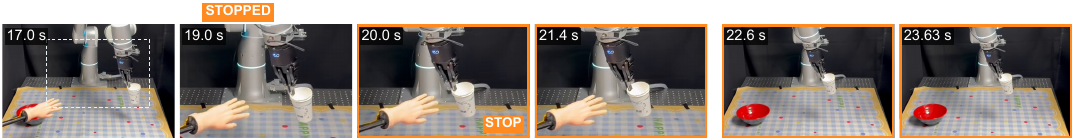}
    \caption{CBF.}\label{fig:real-cbf}
  \end{subfigure}\par
  \begin{subfigure}[b]{0.93\textwidth}
    \centering
    \includegraphics[width=\linewidth]{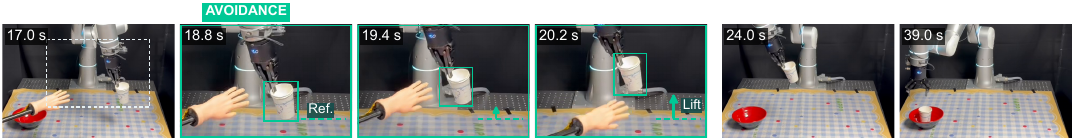}
    \caption{\method{}.}\label{fig:real-crisp}
  \end{subfigure}
  \caption{Dynamic cup pick-and-place with a hand-shaped obstacle moved by an operator. Red boxes mark the collision region in \subref{fig:real-nominal}, orange boxes highlight the stopped gripper in \subref{fig:real-cbf}, and green boxes track the cup in \subref{fig:real-crisp}. Columns 2--4 show a $1.67\times$ enlargement of the region outlined in the first column. Times are relative to each recording.}
  \label{fig:real-process}
\end{figure*}

\begin{table}[!htb]
\TableSetup
\centering
\caption{Dynamic Results with Frozen $\pi_{0.5}$ and Oracle Inputs
(\%; $N=480$ per method).}
\label{tab:pi05}
\begin{tabular*}{0.86\columnwidth}{@{\extracolsep{\fill}}lrrr@{}}
\toprule
Method & \multicolumn{1}{c}{$\mathrm{SC}_{R}\uparrow$} & \multicolumn{1}{c}{TSR$\uparrow$} & \multicolumn{1}{c}{$\mathrm{C}_{R}\downarrow$} \\
\midrule
Nominal & 40.4 & \textbf{94.4} & 59.2 \\
CBF & 59.4 & 73.3 & 28.1 \\
\method{} & \textbf{65.2} & 77.1 & \textbf{24.6} \\
\bottomrule
\end{tabular*}
\end{table}

\subsection{Real-Robot Experiments}
\label{sec:real-robot}

Real-robot cup pick-and-place trials examine how preview and CBF filtering
interact during physical execution on a Flexiv Rizon4 with a GN01 gripper.
Nominal, the CBF baseline, and \method{} use the same policy, fine-tuned
from the released $\pi_{0.5}$ base checkpoint (\text{pi05\_base}) on our
real-robot data and held fixed during evaluation, together with common
robot execution safeguards. The policy receives front and wrist images
and returns ten commands on a 15\,Hz action grid, with asynchronous
queries at 5\,Hz. A robot-specific adapter maps normalized Cartesian
velocity references to controller targets, and an empirical response
model supplies the predictions for preview and CBF filtering. RGB-D
observations provide the obstacle geometry, estimated once before the
static trial and tracked online in the dynamic trial. The protected
proxy covers the EEF and gripper. For the static setting, we use the
zero-gap objective and $\rho=0.2$ in~\eqref{eq:preview-objective}. For the
moving obstacle, the risk term uses
$[0.05\,\mathrm m-\widehat g_{kj}(\boldsymbol{\delta})]_+$ in place of
$[-\widehat g_{kj}(\boldsymbol{\delta})]_+$, with $\rho=0.6$ and unchanged
cost weights. The 50\,mm target is a soft preview objective, while the
CBF filter retains its constraints. Dynamic preview references are
computed asynchronously, aligned with the current command interval,
and checked again before use.

In the static scene, a milk carton obstructs
the approach to the cup. Nominal pushes the carton over without grasping
the cup in the recorded trial. The CBF baseline and \method{} both move
around the carton and place the cup into the bowl. In the dynamic scene,
an operator moves a hand-shaped prop toward
the robot during transport of the grasped cup. Nominal collides with the
approaching obstacle and continues to complete the placement
(Fig.~\ref{fig:real-process}\subref{fig:real-nominal}). The CBF
baseline stops and fails when its estimated constraints
become infeasible within the command bounds
(Fig.~\ref{fig:real-process}\subref{fig:real-cbf}). \method{} adjusts the
robot's motion to avoid the approaching obstacle, then completes the
placement (Fig.~\ref{fig:real-process}\subref{fig:real-crisp}). No obstacle contact is visible in the static trials with the
CBF baseline and \method{} or in the dynamic \method{} trial. Full
recordings of all six real-robot trials are provided in the supplementary
videos.

\begin{figure}[!t]
  \centering
  \begin{subfigure}[b]{\columnwidth}
    \centering
    \includegraphics[width=\linewidth]{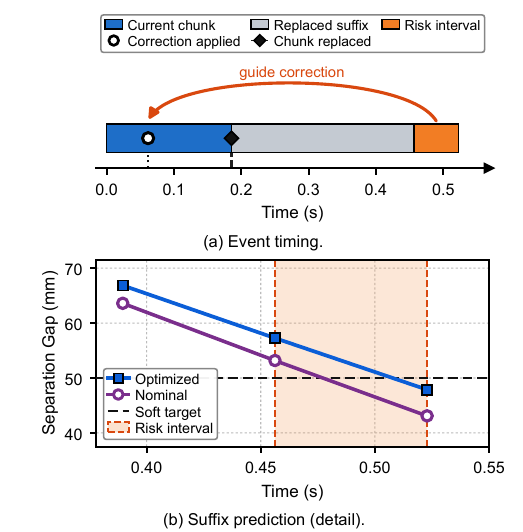}%
    \phantomsubcaption\label{fig:real-event}%
    \phantomsubcaption\label{fig:real-suffix}%
  \end{subfigure}
 \caption{First applied preview correction in the dynamic robot trial.
Both panels use the preview source state as their time origin.
\subref{fig:real-event} The circle and diamond mark correction application and
chunk replacement in the host control log. The curved arrow links the
predicted risk interval in the replaced suffix to the correction it guides.
\subref{fig:real-suffix} The last three nodes show the predicted gap between
the protected robot geometry and the obstacle model, assuming continued
execution of the original chunk. The shaded interval ends at the first
nominal node below the 50\,mm soft target (horizontal dashed line).}
  \label{fig:real-mechanism}
\end{figure}

The control records distinguish reference changes proposed by preview
from corrections required by the CBF constraints. In the static
\method{} trial, the preview module changes the reference on 91 control steps,
with the CBF filter correcting the nominal command at two other steps. In the dynamic trial, the nominal command passes the initial CBF check at all 342 control steps with an obstacle model. At 67 of these steps, the preview module proposes a different reference, which the CBF filter also accepts.
At 13 of these 67 steps, the command is further adjusted to satisfy the common command limits. In both \method{} trials, all commands modified by the preview module pass the CBF check without further correction by that filter. The curved arrow in
Fig.~\ref{fig:real-mechanism}\subref{fig:real-event} shows how a predicted
suffix risk guides the first preview correction applied in the dynamic trial.
Relative to the preview source state, the corrected command passes the CBF
check and is applied at $0.062\,\mathrm{s}$. The next policy query replaces
the chunk at $0.186\,\mathrm{s}$. If execution of that chunk continued,
the nominal separation gap would first fall below the $50\,\mathrm{mm}$
soft target at the end of the $0.456$--$0.523\,\mathrm{s}$ command interval.
At that node, optimization increases the predicted gap from $43.1$ to
$47.9\,\mathrm{mm}$ (Fig.~\ref{fig:real-mechanism}\subref{fig:real-suffix}).

\subsection{Discussion}
\label{sec:discussion}
The results indicate that the value of the policy-generated suffix lies
partly in how the task continues after intervention. Suffix risk can guide
the selection of a different admissible command even when the nominal
command satisfies the current CBF constraints.
The real-robot records illustrate the same mechanism: preview responds
to predicted conflicts along the subsequent motion, while the CBF filter
checks the current command's admissibility. The successful case in
Fig.~\ref{fig:intervention-pairs}\subref{fig:intervention-record} illustrates how these interventions
can support continued task progress, although the outcome depends on
the subsequent policy response. In GO01-A/init25, \method{} intervenes
before either suffix ablation but reaches the horizon without completing
the task, despite receiving 34 policy queries after its last correction.
Therefore, these cases show that the benefit of suffix-informed intervention
should be assessed through its effect on task continuation and safe
completion.

\section{Conclusion and Future Work}
\label{sec:conclusion}
The action suffix replaced at the next policy query can provide useful
information for the current safety intervention. \method{} uses the
complete remaining chunk to predict task motion and jointly optimize
corrections against future risk, while retaining the frozen policy,
its query schedule, and the CBF safety constraints. The experiments
connect this design to three findings: the policy-generated suffix
predicts later motion, its risk can change the current executed command,
and both its original content and its inclusion in the risk objective
improve safe completion in matched closed-loop comparisons. Real-robot
demonstrations further illustrate how a forecast beyond chunk
replacement can influence the current reference during obstacle
avoidance and successful task completion.
Future work will extend the protected geometry from the EEF and gripper
to the full arm and improve obstacle tracking under occlusion and
changing viewpoints. Reducing perception delay will also help align
the predicted conflicts with the state at execution.

\IEEEtriggeratref{25}
\bibliographystyle{CRISPtran}
\bibliography{bibliography/references}
\end{document}